\pdfoutput=1

\documentclass[10pt,twocolumn,letterpaper]{article}

\usepackage[pagenumbers]{cvpr}
\usepackage{colortbl}
\usepackage{flafter}
\usepackage[section]{placeins}

\definecolor{linkblue}{rgb}{0.14,0.32,0.56}
\usepackage[breaklinks,colorlinks,allcolors=linkblue]{hyperref}
\newcommand{\papertitle}{Population-Driven Evaluation for Automated Local Intrinsic Dimension Estimator Design}
\title{\papertitle}
\author{%
  Chuhan Wang\textsuperscript{1}, Bokai Guo\textsuperscript{2}, Jingwen Fu\textsuperscript{3\textdagger}\\[0.35em]
  {\normalsize
   \textsuperscript{1}\,Xi'an Jiaotong University \quad
   \textsuperscript{2}\,Fuzhou University \quad
   \textsuperscript{3}\,Beijing Zhongguancun Academy}%
}
\hypersetup{pdftitle={\papertitle},pdfauthor={Chuhan Wang, Bokai Guo, Jingwen Fu}}

\begin{document}
\maketitle
\begin{NoHyper}%
\begingroup
\renewcommand\thefootnote{\textdagger}%
\footnotetext{Corresponding author.}%
\addtocounter{footnote}{-1}%
\endgroup
\end{NoHyper}%

\begin{abstract}
Developing local intrinsic dimension (LID) estimators that remain accurate
across diverse data geometries and finite-sample conditions is a challenging
task that requires substantial domain expertise and extensive experimentation.
Large language model (LLM)-driven evolutionary program search offers a
promising approach to automating this process, where evaluators play a crucial
role in guiding program selection and revision. However, LID estimation
accuracy depends on factors such as neighborhood scale, sampling density,
noise, and data geometry, making aggregate fitness scores insufficient to
capture the strengths and weaknesses of different programs. To address this
limitation, we introduce PopEvo, a population-feedback-driven evaluator that
leverages comparisons between current and historical programs to provide
informative fitness signals and feedback for program evolution. By examining
programs with different inductive biases, PopEvo identifies complementary
strengths, shared limitations, and capabilities lost during evolution.
Experiments on the public LID-Benchmarks suite demonstrate that PopEvo improves
estimators evolved from ESS, FLIPD, and LIDL, reducing FLIPD's Macro MAE by up
to 28.7\%. Its effectiveness is further validated across three LLM backbones
and downstream adversarial example detection, where PopEvo-evolved ESS improves
mean ROC-AUC by 2.17, 0.36, and 0.92 percentage points on MNIST, SVHN, and
CIFAR-10, respectively. Overall, our findings highlight the value of
population-based feedback for evolving more accurate LID estimators.
\end{abstract}

\section{Introduction}
\label{sec:introduction}

Local intrinsic dimension (LID) characterizes the local growth of probability
mass and supports anomaly detection, adversarial-example detection,
nearest-neighbor search, and representation analysis~\citep{houle2017lid,amsaleg2015estimating,ma2018characterizing,lidbenchmarks}.
Finite-neighborhood observations entangle intrinsic dimension with neighborhood
scale, sampling density, noise, curvature, and manifold structure. Thus,
similar aggregate errors can hide condition-dependent failures. Classical and
learned estimators exploit different geometric signals but rely on assumptions
about local distributions, models, or training data~\citep{levina2004maximum,facco2017estimating,johnsson2014lowbias,tempczyk2022lidl,kamkari2024geometric,stanczuk2024diffusion}.
Reliable estimation across these conditions motivates automated search over
executable programs.

LLM-guided program evolution generates candidates, evaluates them, and retains
an archive for revision~\citep{romeraparedes2024funsearch,liu2024eoh,ye2024reevo}.
Evaluators choose which conditions are tested, how errors are aggregated, and
which programs and feedback guide the next step. Archived programs encode
different inductive biases: comparing them on shared instances can reveal
complementary strengths, shared limitations, and capabilities lost during
evolution. A single fitness score hides these distinctions.

Existing evaluation strategies make limited use of this evidence. Prescribed
objectives such as CVaR and GroupDRO aggregate candidate errors without using
past programs' condition-specific strengths to construct the next evaluation~\citep{rockafellar2000optimization,sagawa2020groupdro}. Co-evolutionary
approaches such as CoCoEvo revise an intermediate evaluation component by
evolving test cases from search experience~\citep{li2025cocoevo}. The remaining
challenge is to convert comparative evidence from current and earlier programs
directly into task selection and fitness signals for new candidates.

\begin{figure*}[t]
    \centering
    \includegraphics[width=0.98\linewidth]{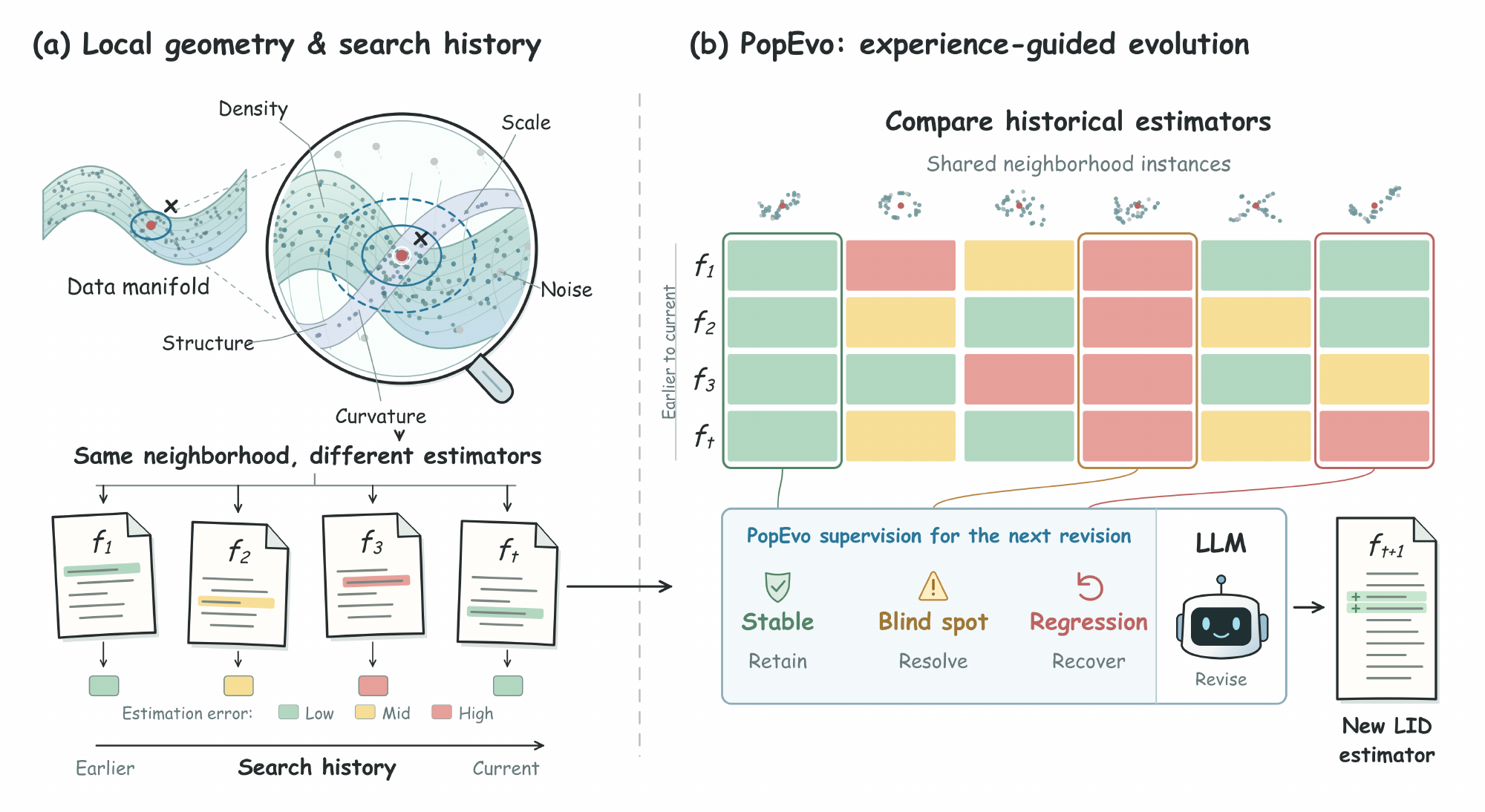}
    \caption{\textbf{PopEvo intuition.} (a) The same local neighborhood can
    expose different estimator weaknesses across search history. (b) PopEvo
    compares historical estimators on shared instances and turns complementary
    strengths, shared limitations, and capabilities lost during evolution into
    supervision for the next LLM-guided revision.}
    \label{fig:popevo-intuition}
\end{figure*}

We introduce \textbf{PopEvo}, a population-feedback-driven evaluator that
addresses this challenge. At scheduled reflections, it reevaluates selected
programs on shared instances across task groups and conditions. It measures
shared difficulty, variation between programs, changes in relative performance
across conditions, and deterioration relative to earlier results. These
signals update task allocation and fitness aggregation, letting search history
directly shape supervision for the next revision. Figure~\ref{fig:popevo-intuition}
illustrates this connection between local geometry, estimator history, and
evaluation guidance.

We evaluate PopEvo on the public LID-Benchmarks suite~\citep{lidbenchmarks}
using three estimator families and three LLM backbones. The study compares
uniform and risk-sensitive evaluators, examines downstream adversarial-example
detection, ablates the population and historical signals, and tests the same
principle in general-purpose coding-agent workflows. Our contributions are:
(i) formulating LID estimator design as LLM-guided evolutionary program search;
(ii) introducing an evaluator that directly converts comparative search
evidence into task allocation and fitness signals; and (iii) analyzing
estimation performance, component contributions, downstream transfer, and
applicability beyond the dedicated evolutionary framework.

\section{Related Work}

\subsection{Local Intrinsic Dimension Estimation}

Local intrinsic dimension (LID) characterizes the local growth rate of probability mass around a data point and has been used to study geometric complexity, anomaly detection, representation quality, and adversarial examples~\citep{houle2017lid,amsaleg2015estimating,ma2018characterizing}. Classical estimators infer LID from local neighborhood statistics. Maximum-likelihood~\citep{levina2004maximum} and two-nearest-neighbor~\citep{facco2017estimating} estimators use distance distributions under local sampling assumptions, while Expected Simplex Skewness (ESS)~\citep{johnsson2014lowbias} exploits angular information in local neighborhoods. These methods are computationally attractive and relatively interpretable, but their accuracy can depend strongly on neighborhood size, sampling density, curvature, and noise~\citep{facco2017estimating,lidbenchmarks}.

More recent methods use learned density or score information to obtain greater flexibility. LIDL~\citep{tempczyk2022lidl} estimates local dimension from likelihood changes across perturbation scales. Normal Bundle~\citep{stanczuk2024diffusion} uses the alignment of diffusion scores with local normal directions, while FLIPD~\citep{kamkari2024geometric} derives a scalable estimator from the Fokker-Planck equation. These approaches broaden the class of usable geometric signals, but introduce dependencies on model training, perturbation design, or diffusion-based representations. Recent benchmark studies further indicate that estimator performance can vary substantially across representations and targeted geometric stressors~\citep{lidbenchmarks}. This motivates search procedures that can discover estimator programs beyond a single predefined analytical or learned family.

\subsection{LLM-Guided Program and Heuristic Evolution}

Large language models have recently been integrated with executable program search and evolutionary selection. FunSearch~\citep{romeraparedes2024funsearch} combines LLM-generated code with automated execution and evaluation to discover mathematical procedures. Eureka~\citep{ma2024eureka} applies a similar generate-and-evaluate paradigm to reward design. EoH~\citep{liu2024eoh} and LLaMEA~\citep{vanstein2024llamea} extend LLM-based evolution to heuristic and metaheuristic generation, treating language models as mutation operators over executable algorithm candidates.

Other systems enrich this basic loop with population structure and language-based feedback. ReEvo~\citep{ye2024reevo} uses short- and long-term reflections to summarize useful changes from previous heuristic trajectories. AlphaEvolve~\citep{novikov2025alphaevolve} and OpenEvolve~\citep{sharma2025openevolve} support broader program-level evolution through population management, multiple objectives, island-based search, or execution artifacts. Alongside advances in population structure and language-based feedback, evaluator design is an important dimension of program evolution.

\subsection{Adaptive Evaluation and Co-Evolution}

Evaluation objectives and task-selection rules also shape optimization. CVaR~\citep{rockafellar2000optimization} targets tail losses, GroupDRO~\citep{sagawa2020groupdro} upweights high-loss groups, and Prioritized Level Replay~\citep{jiang2021plr} revisits levels with high estimated learning potential. In these approaches, losses or learning progress translate directly into an objective or sampling priority. The resulting supervision is organized around a learner's performance across tasks, rather than accumulated comparisons across an evolving program population.

A complementary line allows evaluation components to change with search experience. CoCoEvo~\citep{li2025cocoevo} co-evolves programs alongside discriminative test cases, drawing on experience gathered across programs to refine an evolving test suite that in turn shapes subsequent search. Historical experience thus reaches future supervision through the evolution of an intermediate evaluation component rather than directly informing task allocation and fitness weighting.

\section{Method}
\label{sec:method}

\subsection{Problem Formulation}
\label{sec:problem-formulation}

We study how to improve local intrinsic dimension (LID) estimators by
applying an LLM-driven program evolution framework. Let \(f\) denote an
estimator program that maps a local neighborhood \(x_i\) to an estimate
\(\hat d_i=f(x_i)\) of its ground-truth LID \(d_i\). Following the evaluation
protocol, we measure the clipped relative error
\begin{equation}
e_i(f)=
\operatorname{clip}\!\left(
\frac{|f(x_i)-d_i|}{\max(d_i,1)},\,0,\,L_{\max}
\right).
\label{eq:query-error}
\end{equation}
At iteration \(t\), the LLM generates a new program \(f_t\) from programs
retained in the archive \(\mathcal A_t\). The evaluator aggregates the errors
in Equation~\ref{eq:query-error} according to its scoring rule and assigns
\(f_t\) a scalar fitness \(q_t\) for archive update and parent selection.

\begin{figure*}[t]
\centering
\includegraphics[width=0.90\linewidth]{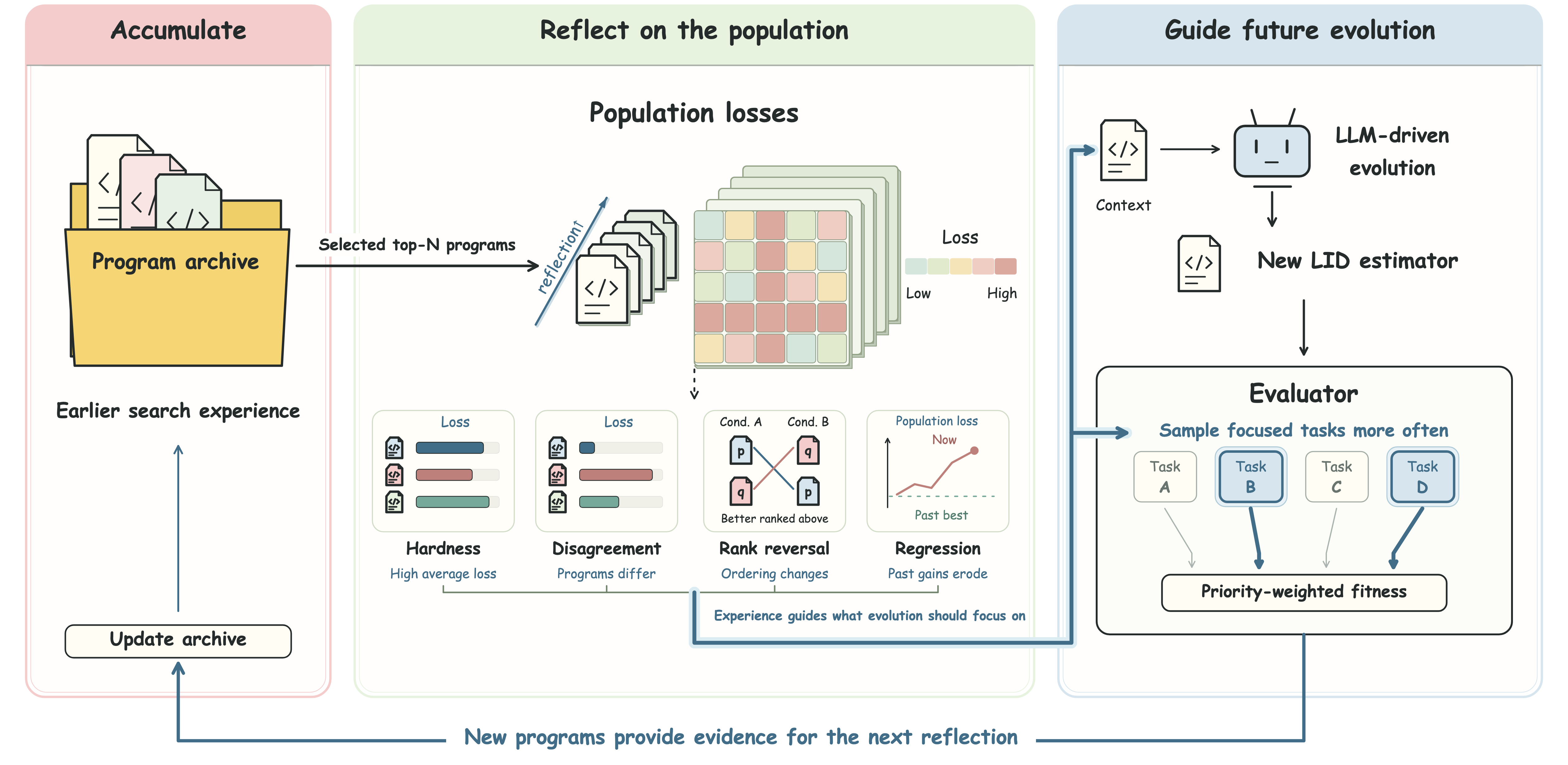}
\caption{Overview of PopEvo. Population reflection converts shared evaluations
into task priorities. Reflection-guided evolution uses them for task allocation
and fitness aggregation; newly generated programs then support the next
reflection.}
\label{fig:popevo-experience}
\end{figure*}

Let \(z_t\) denote the evaluator state. The interaction among program
generation, evaluation, archive update, and evaluator-state update is
summarized as
\begin{equation}
\begin{gathered}
(\mathcal A_t,z_t)
\xrightarrow{\mathrm{gen.}} f_t
\xrightarrow{\mathrm{eval.}} q_t
\xrightarrow{\mathrm{archive}} \mathcal A_{t+1},\\[-2pt]
z_{t+1}=\mathcal R(z_t,\mathcal A_{t+1}).
\end{gathered}
\label{eq:evolution-loop}
\end{equation}
Between scheduled state updates, \(z_{t+1}=z_t\). A scalar fitness records
the preference assigned to an individual candidate, but does not by itself
identify shared population failures, differences among programs,
condition-dependent rankings, or deterioration relative to earlier
populations. Our goal is therefore to construct an evaluator state that
summarizes these aspects of the ongoing search and converts them into
subsequent evaluation decisions (Figure~\ref{fig:popevo-experience}).

\subsection{Population Reflection}
\label{sec:population-reflection}

\noindent\textbf{Shared population audit.}
Let \(r\) index the current PopEvo state and let
\(\mathcal C=\{c_j\}_{j=1}^{J}\) denote a set of \(J\) predefined evaluation
conditions, such as different noise levels. At a scheduled reflection, PopEvo
selects the \(N\) highest-ranked distinct valid programs and reevaluates them
on shared instances from all \(G\) task groups under every condition in
\(\mathcal C\). The resulting population-audit tensor is
\begin{equation}
\mathbf L_r=
\bigl[L_{r,p,g,c_j}\bigr]
\in[0,L_{\max}]^{N\times G\times J},
\label{eq:audit-tensor}
\end{equation}
where \(L_{r,p,g,c_j}\) is the loss of program \(f_p\) on task group \(g\)
under condition \(c_j\). The PopEvo state and its scheduled update are
\begin{equation}
\begin{aligned}
z_r &= (\mathbf P_r,\{L_{r,g}^{\star}\}_{g=1}^{G}), \\
z_{r+1} &= \mathcal R_{\mathrm{PopEvo}}(z_r,\mathbf L_r).
\end{aligned}
\label{eq:popevo-state-update}
\end{equation}
The updated state contains the next task-allocation distribution
\(\mathbf P_{r+1}\) and updated historical references.

We first aggregate each program over conditions and represent the resulting
population-level loss profile by its empirical distribution:
\begin{equation}
\begin{aligned}
m_{r,p,g}
&=
\mathbb E_{c\sim\operatorname{Unif}(\mathcal C)}
\!\left[L_{r,p,g,c}\right], \\
\widehat{\mu}_{r,g}
&=
\frac{1}{N}\sum_{p=1}^{N}\delta_{m_{r,p,g}}.
\end{aligned}
\label{eq:reflection-losses}
\end{equation}
Here, \(m_{r,p,g}\) is the condition-averaged loss of program \(p\) on group
\(g\), while \(\widehat{\mu}_{r,g}\) is the empirical distribution of these
losses across the reflected population. Shared instances ensure that the
observed differences are not induced by assigning different evaluation tasks
to different programs.

\noindent\textbf{Population and condition diagnostics.}
PopEvo extracts three direct population and historical diagnostics:
\begin{equation}
\begin{aligned}
H_{r,g}
&=
\frac{\mathbb E_{m\sim\widehat{\mu}_{r,g}}[m]}{L_{\max}},\\
D_{r,g}
&=
\operatorname{clip}\!\left(
\frac{\operatorname{IQR}(\widehat{\mu}_{r,g})}
{\max\!\left(\operatorname{Med}(\widehat{\mu}_{r,g}),\epsilon\right)},
0,1
\right),\\
R_{r,g}
&=
\operatorname{clip}\!\left(
\frac{[\mathbb E_{m\sim\widehat{\mu}_{r,g}}[m]-L_{r,g}^{\star}]_{+}}
{\max(L_{r,g}^{\star},\epsilon)},
0,1
\right).
\end{aligned}
\label{eq:population-diagnostics}
\end{equation}
Here, $[u]_{+}=\max(u,0)$.
The normalized population risk \(H_{r,g}\)
measures shared difficulty, the robust population dispersion \(D_{r,g}\)
measures performance variation across programs, and the one-sided historical
drawdown \(R_{r,g}\) measures deterioration relative to the lowest population
loss level recorded before the current reflection. We set \(R_{r,g}=0\) at the
first reflection and update the historical reference only after computing the
current drawdown:
\[
L_{r+1,g}^{\star}
=
\min\!\left(
L_{r,g}^{\star},
\mathbb E_{m\sim\widehat{\mu}_{r,g}}[m]
\right).
\]

To measure whether comparative program performance persists across
conditions, define
\(
\Delta_{r,p,q,g}^{(c_j)}
=L_{r,p,g,c_j}-L_{r,q,g,c_j}
\)
and, for \(1\leq j<k\leq J\), the eligible program-pair set
\[
\mathcal E_{r,g}^{j,k}
=
\left\{
(p,q):
|\Delta_{r,p,q,g}^{(c_j)}|>\epsilon,\;
|\Delta_{r,p,q,g}^{(c_k)}|>\epsilon
\right\}.
\]
The condition-averaged pairwise discordance is
\begin{equation}
C_{r,g}
=
\frac{
\displaystyle
\sum_{1\leq j<k\leq J}
\sum_{(p,q)\in\mathcal E_{r,g}^{j,k}}
\mathbb I\!\left[
\Delta_{r,p,q,g}^{(c_j)}
\Delta_{r,p,q,g}^{(c_k)}<0
\right]
}{
\displaystyle
\sum_{1\leq j<k\leq J}
|\mathcal E_{r,g}^{j,k}|
}.
\label{eq:condition-discordance}
\end{equation}
Thus, \(C_{r,g}\) estimates how frequently an eligible program pair reverses
its ordering across evaluation conditions. We set \(C_{r,g}=0\) when the
denominator in Equation~\ref{eq:condition-discordance} is zero.

\noindent\textbf{Hierarchical task allocation.}
The normalized scores induce a hierarchical allocation over three
current-population regimes. For \(u\in[0,1]\), let \(\bar u=1-u\) denote its
complementary coordinate. We calibrate condition discordance within
\([\alpha,1]\) and construct the task-state representation
\begin{equation}
\begin{aligned}
\boldsymbol\pi_{r,g}
&=
\begin{bmatrix}
\pi^{\mathrm F}_{r,g} &
\pi^{\mathrm B}_{r,g} &
\pi^{\mathrm M}_{r,g}
\end{bmatrix}^{\!\top}
\\
&:=
\begin{bmatrix}
D_{r,g} &
\bar D_{r,g}H_{r,g} &
\bar D_{r,g}\bar H_{r,g}
\end{bmatrix}^{\!\top}
\in\Delta^2,\\
\widetilde C_{r,g}^{(\alpha)}
&=
\alpha\bar C_{r,g}+C_{r,g},\\
\boldsymbol\phi_{r,g}
&=
\begin{bmatrix}
\widetilde C_{r,g}^{(\alpha)}\pi^{\mathrm F}_{r,g} &
\pi^{\mathrm B}_{r,g} &
R_{r,g} &
\pi^{\mathrm M}_{r,g}
\end{bmatrix}^{\!\top}.
\end{aligned}
\label{eq:task-state-representation}
\end{equation}
The coordinates of \(\boldsymbol\pi_{r,g}\) represent, respectively, a
discriminative frontier, a shared blind spot, and a consistently low-loss
state. High dispersion assigns mass to the frontier; the remaining consensus
mass is separated by population risk into blind-spot and low-loss states.
Condition discordance calibrates the frontier coordinate, while historical
regression remains independent of this current-population decomposition.

Let
\(\mathbf w=[w_F,w_B,w_R,w_M]^{\top}\in\mathbb R_{+}^{4}\)
encode the evaluator preference over these four search states. PopEvo converts
the state representation into the next task-allocation distribution as
\begin{equation}
P_{r+1}(g)
=
(1-\rho)
\frac{\mathbf w^{\top}\boldsymbol\phi_{r,g}}
{\sum_{g'=1}^{G}\mathbf w^{\top}\boldsymbol\phi_{r,g'}}
+\frac{\rho}{G}.
\label{eq:priority-distribution}
\end{equation}
For a nonzero denominator, Equation~\ref{eq:priority-distribution} defines a
valid distribution satisfying
\(\sum_{g=1}^{G}P_{r+1}(g)=1\) and
\(P_{r+1}(g)\geq\rho/G\). If all state utilities are zero, we set
\(\mathbf P_{r+1}\) to the uniform distribution. Consequently, PopEvo translates
the reflected population evidence directly into task-selection pressure
through \(\mathbf P_{r+1}\).

\subsection{Reflection-Guided Program Evolution}
\label{sec:reflection-guided-evolution}

Between two scheduled reflections, PopEvo keeps the reflected state fixed and
applies it to every newly generated program. Under state \(z_r\), PopEvo samples
\(K\) task groups without replacement, evaluates \(f_t\) on the selected
groups, and computes its aggregate loss and fitness as
\begin{equation}
\begin{aligned}
S_t
&\sim
\operatorname{SampleWOR}(\mathbf P_r,K),\\
\mathcal L_t
&=
\frac{
\sum_{g\in S_t}P_r(g)\,\ell_{t,g}
}{
\sum_{g\in S_t}P_r(g)
},\\
q_t
&=
\exp\!\left(-\mathcal L_t\right).
\end{aligned}
\label{eq:evolution-score}
\end{equation}
where \(\ell_{t,g}\) is the loss of program \(f_t\) on task group \(g\).
Thus, \(\mathbf P_r\) controls both which task groups are evaluated and how
strongly their losses affect candidate fitness. The evolutionary algorithm
uses \(q_t\) for archive update and parent selection; the resulting archive
provides new population evidence at the next reflection.
Algorithm~\ref{alg:popevo-main} summarizes this feedback loop.
Appendices~\ref{app:popevo} and~\ref{app:protocol} provide the full procedure
and implementation details.

\newcounter{mainalgorithm}
\begin{figure}[t]
\centering
\refstepcounter{mainalgorithm}\label{alg:popevo-main}
\begin{minipage}{\columnwidth}
\small
\hrule\vspace{4pt}
\textbf{Algorithm \themainalgorithm. PopEvo-guided program evolution}\par
\vspace{4pt}\hrule\vspace{4pt}
\newcommand{\mainalgline}[2]{%
  \noindent\makebox[1.5em][r]{#1}\hspace{0.45em}%
  \parbox[t]{\dimexpr\linewidth-1.95em\relax}{#2}\par\vspace{1.5pt}}
\mainalgline{1}{\textbf{Input:} $f_0$, task groups, conditions $\mathcal C$, fixed prompt template $b_r$, reflection steps $\mathcal T_{\rm ref}$, budget $T$.}
\mainalgline{2}{Set $\mathcal A_0=\{f_0\}$, $\mathbf P_0=\mathbf 1/G$, $L_{0,g}^{\star}=+\infty$, and $r=0$.}
\mainalgline{3}{\textbf{for} $t=1,\ldots,T$ \textbf{do}}
\mainalgline{4}{$\quad f_t\leftarrow\operatorname{LLM}(\mathcal A_t,b_r)$; sample $K$ distinct groups by $\mathbf P_r$.}
\mainalgline{5}{$\quad$ Evaluate group losses and compute fitness $q_t$ by Eq.~\ref{eq:evolution-score}.}
\mainalgline{6}{$\quad$ Update archive $\mathcal A_{t+1}$ with $(f_t,q_t)$.}
\mainalgline{7}{$\quad$ \textbf{if} $t\in\mathcal T_{\rm ref}$ \textbf{then}}
\mainalgline{8}{$\qquad$ Audit the top $N$ distinct programs on shared instances to form $\mathbf L_r$.}
\mainalgline{9}{$\qquad$ Compute $H,D,C,R,\boldsymbol\phi$; update $L_{r+1,g}^{\star}$ and $\mathbf P_{r+1}$.}
\mainalgline{10}{$\qquad r\leftarrow r+1$.}
\mainalgline{11}{$\quad$ \textbf{end if}}
\mainalgline{12}{\textbf{end for}; \textbf{return} the final archive.}
\vspace{2pt}\hrule
\end{minipage}
\end{figure}

\par\medskip\noindent\textbf{Search-progress calibration.}
Because $\mathbf P_r$ selects evaluation tasks and weights candidate fitness,
it influences archive updates, parent selection, and the quality of later
programs. For analysis, consider continuations from the same
reflected archive under different task priorities. Fix a reflection state
$s$ (archive and audit), along with the proposal rule, update rule, budget,
and external quality measure. We define the \emph{continuation gain}
$J_s(\mathbf P)$ as the expected change in archive quality by the next
reflection under priorities $\mathbf P$. At the uniform baseline
$\mathbf P_0=\mathbf 1/G$, the gradient
$\mathbf m_s=\nabla J_s(\mathbf P_0)$ describes the local response of this
gain to changes in task allocation.

At the same state, let $u_s(g)=\mathbf w^{\top}\boldsymbol\phi_{r,g}$ be the
nonnegative diagnostic score and $\bar u_s=G^{-1}\sum_g u_s(g)>0$.
Equation~\ref{eq:priority-distribution} gives the PopEvo update
\begin{equation}
\mathbf P_s^{\mathrm{PopEvo}}
=(1-\rho)\frac{\mathbf u_s}{G\bar u_s}+\rho\mathbf P_0.
\label{eq:feedback-calibration-priority}
\end{equation}
When $\rho<1$, this update favors groups with above-average scores. Whether
that direction improves search depends on how well the scores track marginal
continuation gain. We express this alignment, up to a common offset and
bounded mismatch, as
\begin{equation}
\mathbf m_s=b_s\mathbf 1+a_s\mathbf u_s+\mathbf e_s,
\qquad a_s>0,\quad\|\mathbf e_s\|_\infty\leq\varepsilon_s.
\label{eq:feedback-calibration-assumption}
\end{equation}
The common offset does not affect a redistribution of probabilities.

Under this condition, we can bound the expected effect of the update.

\newcounter{feedbacktheorem}
\noindent\refstepcounter{feedbacktheorem}\label{thm:feedback-gain}%
\textbf{Theorem \thefeedbacktheorem\ (calibrated feedback gain).}
If Equation~\ref{eq:feedback-calibration-assumption} holds and $J_s$ has an
$M_s$-Lipschitz gradient along the update, then, with
$\boldsymbol\Delta_s=\mathbf P_s^{\mathrm{PopEvo}}-\mathbf P_0$,
\begin{equation}
\begin{aligned}
J_s(\mathbf P_s^{\mathrm{PopEvo}})-J_s(\mathbf P_0)
\geq{}&a_s\mathbf u_s^{\top}\boldsymbol\Delta_s
-\varepsilon_s\|\boldsymbol\Delta_s\|_1\\
&-\tfrac12M_s\|\boldsymbol\Delta_s\|_2^2.
\end{aligned}
\label{eq:feedback-calibration-gain}
\end{equation}
Here $\mathbf u_s^{\top}\boldsymbol\Delta_s\geq0$: score alignment can
increase expected gain, while calibration error and curvature reduce the
guarantee. The bound guarantees a positive gain when the first term exceeds
the other two. Appendix~\ref{app:feedback-calibration-proof} gives the proof.

\section{Experiments}
\label{sec:experiments}

\begin{table*}[t]
  \centering
  \definecolor{ESSone}{HTML}{F8F3EF}
  \definecolor{ESStwo}{HTML}{F1E3DA}
  \definecolor{ESSthree}{HTML}{E7CDBE}
  \definecolor{ESSfour}{HTML}{D8AE98}
  \definecolor{FLIPDone}{HTML}{F2F5F7}
  \definecolor{FLIPDtwo}{HTML}{DFE8ED}
  \definecolor{FLIPDthree}{HTML}{C7D8E2}
  \definecolor{FLIPDfour}{HTML}{A8C1D1}
  \definecolor{LIDLnineOne}{HTML}{F3F6F1}
  \definecolor{LIDLnineTwo}{HTML}{E4ECE0}
  \definecolor{LIDLnineThree}{HTML}{CEDDC8}
  \definecolor{LIDLnineFour}{HTML}{AFC4A6}
  \definecolor{LIDLeightOne}{HTML}{F5F3F6}
  \definecolor{LIDLeightTwo}{HTML}{E9E3EC}
  \definecolor{LIDLeightThree}{HTML}{D7CCDC}
  \definecolor{LIDLeightFour}{HTML}{BEADC7}
  \caption{Main evaluator comparison for ESS, FLIPD, and LIDL evolution.
  ESS and FLIPD use eight groups;
  LIDL uses the seven tasks available in the source results and is reported
  at both sensitive settings $\delta\in\{9,8\}$. Overall MAE is the
  arithmetic mean of the three backbone Macro MAEs within each estimator
  setting. The best evolved MAE
  and highest wins in each column are bolded independently; ``--'' marks
  wins as not applicable for the initial program.}
  \label{tab:main-results-rewrite}
  \begingroup
  \scriptsize
  \setlength{\tabcolsep}{1.0pt}
  \renewcommand{\arraystretch}{1.08}
  \begin{tabular*}{\textwidth}{@{\extracolsep{\fill}}lcccccccc@{}}
    \toprule
    & \multicolumn{4}{c}{\textbf{ESS}} & \multicolumn{4}{c}{\textbf{FLIPD}} \\
    \cmidrule(lr){2-5}\cmidrule(lr){6-9}
    \textbf{Evaluator}
    & \textbf{DeepSeek V4 Pro} & \textbf{Claude Sonnet 5} & \textbf{GPT-5.6 Terra} & \textbf{Overall}
    & \textbf{DeepSeek V4 Pro} & \textbf{Claude Sonnet 5} & \textbf{GPT-5.6 Terra} & \textbf{Overall} \\
    & \textbf{MAE}$\downarrow$ / \textbf{Wins/8}$\uparrow$
    & \textbf{MAE}$\downarrow$ / \textbf{Wins/8}$\uparrow$
    & \textbf{MAE}$\downarrow$ / \textbf{Wins/8}$\uparrow$    & \textbf{MAE}$\downarrow$
    & \textbf{MAE}$\downarrow$ / \textbf{Wins/8}$\uparrow$
    & \textbf{MAE}$\downarrow$ / \textbf{Wins/8}$\uparrow$
    & \textbf{MAE}$\downarrow$ / \textbf{Wins/8}$\uparrow$ & \textbf{MAE}$\downarrow$ \\
    \midrule
    Initial
      & \cellcolor{ESStwo}1.133 / -- & \cellcolor{ESStwo}1.133 / -- & \cellcolor{ESStwo}1.133 / -- & \cellcolor{black!5}1.133
      & \cellcolor{FLIPDtwo}87.194 / -- & \cellcolor{FLIPDtwo}87.194 / -- & \cellcolor{FLIPDtwo}87.194 / -- & \cellcolor{black!5}87.194 \\
    Simple Average
      & \cellcolor{ESSone}1.287 / 2 & \cellcolor{ESSone}1.197 / 3 & \cellcolor{ESStwo}1.133 / 3 & \cellcolor{black!5}1.206
      & \cellcolor{FLIPDone}176.603 / 5 & \cellcolor{FLIPDone}104.217 / 4 & \cellcolor{FLIPDtwo}87.194 / 0 & \cellcolor{black!5}122.671 \\
    GroupDRO
      & \cellcolor{ESSthree}1.098 / 4 & \cellcolor{ESSthree}1.101 / 3 & \cellcolor{ESStwo}1.154 / \textbf{4} & \cellcolor{black!5}1.118
      & \cellcolor{FLIPDthree}82.014 / 5 & \cellcolor{FLIPDthree}81.336 / 5 & \cellcolor{FLIPDtwo}87.194 / 0 & \cellcolor{black!5}83.515 \\
    CVaR
      & \cellcolor{ESStwo}1.138 / 4 & \cellcolor{ESSthree}1.088 / \textbf{4} & \cellcolor{ESSone}1.181 / 2 & \cellcolor{black!5}1.136
      & \cellcolor{FLIPDthree}82.607 / 5 & \cellcolor{FLIPDthree}81.968 / 5 & \cellcolor{FLIPDfour}\textbf{84.046} / \textbf{3} & \cellcolor{black!5}82.874 \\
    \textbf{PopEvo (ours)}
      & \cellcolor{ESSfour}\textbf{1.050} / \textbf{5} & \cellcolor{ESSfour}\textbf{0.908} / 2 & \cellcolor{ESSfour}\textbf{1.120} / 3 & \cellcolor{black!5}\textbf{1.026}
      & \cellcolor{FLIPDfour}\textbf{62.197} / \textbf{6} & \cellcolor{FLIPDfour}\textbf{64.493} / \textbf{7} & \cellcolor{FLIPDthree}85.916 / \textbf{3} & \cellcolor{black!5}\textbf{70.869} \\
    \bottomrule
  \end{tabular*}

  \par\vspace{4pt}
  \begin{tabular*}{\textwidth}{@{\extracolsep{\fill}}lcccccccc@{}}
    \toprule
    & \multicolumn{4}{c}{\textbf{LIDL ($\delta=9$)}}
    & \multicolumn{4}{c}{\textbf{LIDL ($\delta=8$)}} \\
    \cmidrule(lr){2-5}\cmidrule(lr){6-9}
    \textbf{Evaluator}
    & \textbf{DeepSeek V4 Pro} & \textbf{Claude Sonnet 5} & \textbf{GPT-5.6 Terra} & \textbf{Overall}
    & \textbf{DeepSeek V4 Pro} & \textbf{Claude Sonnet 5} & \textbf{GPT-5.6 Terra} & \textbf{Overall} \\
    & \textbf{MAE}$\downarrow$ / \textbf{Wins/7}$\uparrow$
    & \textbf{MAE}$\downarrow$ / \textbf{Wins/7}$\uparrow$
    & \textbf{MAE}$\downarrow$ / \textbf{Wins/7}$\uparrow$    & \textbf{MAE}$\downarrow$
    & \textbf{MAE}$\downarrow$ / \textbf{Wins/7}$\uparrow$
    & \textbf{MAE}$\downarrow$ / \textbf{Wins/7}$\uparrow$
    & \textbf{MAE}$\downarrow$ / \textbf{Wins/7}$\uparrow$ & \textbf{MAE}$\downarrow$ \\
    \midrule
    Initial
      & \cellcolor{LIDLnineTwo}18.9446 / -- & \cellcolor{LIDLnineOne}18.9446 / -- & \cellcolor{LIDLnineOne}18.9446 / -- & \cellcolor{black!5}18.9446
      & \cellcolor{LIDLeightOne}21.1568 / -- & \cellcolor{LIDLeightOne}21.1568 / -- & \cellcolor{LIDLeightTwo}21.1568 / -- & \cellcolor{black!5}21.1568 \\
    Simple Average
      & \cellcolor{LIDLnineOne}19.5376 / 2 & \cellcolor{LIDLnineOne}18.9446 / 0 & \cellcolor{LIDLnineThree}16.9113 / \textbf{5} & \cellcolor{black!5}18.4645
      & \cellcolor{LIDLeightTwo}20.1083 / 4 & \cellcolor{LIDLeightOne}21.1568 / 0 & \cellcolor{LIDLeightThree}20.7815 / 3 & \cellcolor{black!5}20.6822 \\
    GroupDRO
      & \cellcolor{LIDLnineThree}17.3727 / \textbf{5} & \cellcolor{LIDLnineTwo}16.8470 / 3 & \cellcolor{LIDLnineTwo}18.5255 / 4 & \cellcolor{black!5}17.5817
      & \cellcolor{LIDLeightTwo}20.8535 / 2 & \cellcolor{LIDLeightFour}\textbf{18.4116} / \textbf{5} & \cellcolor{LIDLeightOne}21.1758 / 2 & \cellcolor{black!5}20.1470 \\
    CVaR
      & \cellcolor{LIDLnineTwo}18.8025 / 4 & \cellcolor{LIDLnineThree}13.2871 / \textbf{7} & \cellcolor{LIDLnineOne}18.9446 / 0 & \cellcolor{black!5}17.0114
      & \cellcolor{LIDLeightThree}18.6323 / 5 & \cellcolor{LIDLeightTwo}21.0671 / 1 & \cellcolor{LIDLeightTwo}21.1568 / 0 & \cellcolor{black!5}20.2854 \\
    \textbf{PopEvo (ours)}
      & \cellcolor{LIDLnineFour}\textbf{16.1110} / \textbf{5} & \cellcolor{LIDLnineFour}\textbf{9.8999} / \textbf{7} & \cellcolor{LIDLnineFour}\textbf{16.2730} / \textbf{5} & \cellcolor{black!5}\textbf{14.0946}
      & \cellcolor{LIDLeightFour}\textbf{16.5140} / \textbf{7} & \cellcolor{LIDLeightThree}20.5964 / 2 & \cellcolor{LIDLeightFour}\textbf{20.2514} / \textbf{4} & \cellcolor{black!5}\textbf{19.1206} \\
    \bottomrule
  \end{tabular*}
  \endgroup
\end{table*}

\subsection{Setups}
\label{sec:experimental-setups}

We evaluate PopEvo on local intrinsic
dimension (LID) estimator evolution. The experiments test whether
population-level and history-dependent feedback improves estimator quality
under a shared search budget, whether the effect is consistent across LLM
backbones, and whether the resulting estimators transfer to a downstream
adversarial-example detection task.

\noindent\textbf{Benchmark and evolution protocol.}
Our evolution suite contains 24 synthetic manifolds and heterogeneous-LID
mixtures organized into eight equally weighted task groups. Synthetic
manifolds are evaluated in both clean and Gaussian-noise conditions
($\sigma=0.01$). OpenEvolve v0.3.2~\citep{sharma2025openevolve} provides the
evolutionary framework. All comparisons share the initial estimator program,
prompt, and search budget.

\noindent\textbf{Backbones and evaluators.}
DeepSeek V4 Pro is the primary backbone; Claude Sonnet 5 and GPT-5.6 Terra
test backbone sensitivity. Baselines are Simple Average,
GroupDRO~\citep{sagawa2020groupdro}, and CVaR~\citep{rockafellar2000optimization}.
We evolve
ESS~\citep{johnsson2014lowbias} as the primary initialization, with
FLIPD~\citep{kamkari2024geometric} and LIDL~\citep{tempczyk2022lidl}
testing generality across estimator families.

\subsection{Experimental Results}
\label{sec:experimental-results}

\subsubsection{Main Performance}
\label{sec:main-performance}

\noindent\textbf{Evaluation focus.}
We evaluate evolved estimators on the external
LID-Benchmarks datasets~\citep{lidbenchmarks}, distinct from the evolution
suite, and test consistency across LLM backbones and estimator families.
Table~\ref{tab:main-results-rewrite} compares four evaluators on ESS, FLIPD,
and LIDL, with two sensitivity settings for LIDL. Its Overall MAE column
summarizes the three backbone results for each estimator setting. We assess the selected
programs by Macro MAE across task groups and by the number of groups improved
relative to the corresponding initial estimator. Macro MAE measures the size
of the aggregate error, whereas task-group wins show how broadly a method's
gains are distributed. Both are needed because a low average error can
coexist with losses on individual groups. The evaluators' internal search
scores are method-specific, so final accuracy is compared using these common
benchmark outcomes.

\noindent\textbf{ESS results.}
Starting from ESS (1.133), PopEvo obtains the lowest Macro MAE on all three
backbones: 1.050 on DeepSeek V4 Pro, 0.908 on Claude Sonnet 5, and 1.120 on
GPT-5.6 Terra. These are reductions of 7.3\%, 19.9\%, and 1.1\%. The next-best
evaluators are GroupDRO (1.098), CVaR (1.088), and Simple Average (1.133),
respectively.

The Claude result has the lowest aggregate MAE but improves only two of eight
groups relative to initial ESS, compared with four for CVaR; its gain is
concentrated in fewer groups.

\noindent\textbf{FLIPD results.}
PopEvo also improves FLIPD relative to its initial Macro MAE of 87.194 with
every backbone, reaching 62.197, 64.493, and 85.916. The corresponding
reductions are 28.7\%, 26.0\%, and 1.5\%. On DeepSeek and Claude, its errors
are well below the next-best GroupDRO values of 82.014 and 81.336, while on
GPT-5.6 Terra, CVaR is best (84.046 versus 85.916). Thus, PopEvo improves on
both initial programs in all six ESS/FLIPD settings and leads five of the six
evaluator comparisons, though the strongest baseline depends on the backbone
and initialization.
The LID-Benchmarks study reports that FLIPD estimates are sensitive to the
diffusion time $t$ and selects $t$ by minimizing test-set MAE when the true
LID is known~\citep{lidbenchmarks}. We omit this ground-truth-guided choice
of $t$ to test whether the evaluators can still guide useful changes without
an oracle-selected parameter. PopEvo's improvements on all three FLIPD
backbones show that such changes are possible, although their magnitude
varies by backbone.

\noindent\textbf{LIDL across two $\delta$ settings.}
To test whether PopEvo's gains persist across choices of LIDL's sensitive
parameter $\delta$, we evaluate $\delta=9$ and $\delta=8$~\citep{lidbenchmarks}.
At $\delta=9$, PopEvo leads on all three backbones---DeepSeek (16.1110),
Claude (9.8999), and GPT-5.6 Terra (16.2730)---improving over the
initialization (18.9446) in every case, improving all seven Claude tasks, and
achieving the lowest Overall MAE (14.0946). At $\delta=8$, PopEvo leads on
DeepSeek (16.5140, improving all seven tasks) and GPT-5.6 Terra (20.2514),
while GroupDRO leads on Claude (18.4116); PopEvo again attains the lowest
Overall MAE (19.1206). Across both settings, PopEvo improves over
initialization in all six backbone comparisons and leads in five.

Together, these results span three distinct estimator designs: angular ESS,
diffusion-based FLIPD, and likelihood-based LIDL. PopEvo improves upon the
corresponding initialization in every tested setting, indicating that its
feedback can guide search across estimator formulations.

\FloatBarrier
\subsubsection{Component Ablations}
\label{sec:further-analysis}

\begin{table}[!t]
  \centering
  \caption{Component ablation on DeepSeek V4 Pro. $\Delta$ is the
    increase in Macro MAE over Full PopEvo.}
  \label{tab:component-ablation}
  \footnotesize
  \setlength{\tabcolsep}{3pt}
  \renewcommand{\arraystretch}{1.20}
  \begin{tabular*}{\columnwidth}{@{\extracolsep{\fill}}lccc@{}}
      \toprule
      \textbf{Variant} & \textbf{Macro MAE}$\downarrow$ & \textbf{$\Delta$} & \textbf{Worse/8} \\
      \midrule
      \textbf{Full PopEvo} & \textbf{1.050} & -- & -- \\
      \midrule
      w/o frontier & 1.491 & +0.441 & 6/8 \\
      w/o mastered & 1.077 & +0.027 & 5/8 \\
      w/o regression & 1.076 & +0.026 & 4/8 \\
      w/o blind spot & 1.306 & +0.256 & 5/8 \\
      \bottomrule
  \end{tabular*}
\end{table}

\begin{figure}[!t]
  \centering
  \includegraphics[width=\columnwidth]{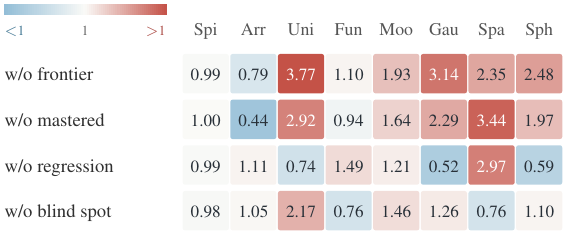}
  \caption{Task-wise MAE ratios under component ablation. Each
    cell is the variant's MAE divided by Full PopEvo's MAE on the indicated
    case; values above 1.00 indicate degradation.}
  \label{fig:component-ablation}
\end{figure}

We examine the necessity of the four feedback signals by removing each
component from PopEvo while keeping the remaining search procedure unchanged.
In Table~\ref{tab:component-ablation}, Worse/8 counts cases with higher MAE
than Full PopEvo.
The complete PopEvo achieves the lowest Macro MAE. Removing the frontier signal causes the largest aggregate
degradation, increasing Macro MAE from 1.050 to 1.491, followed by removing
the blind-spot signal, which increases it to 1.306. Frontier and blind-spot
feedback thus guide the search toward underexplored regions.

Removing mastered or regression changes aggregate MAE only slightly, yet
both variants worsen several benchmark cases. The task-level matrix reveals
these losses.

Figure~\ref{fig:component-ablation} locates the affected cases: removing
frontier raises MAE on Uni to 3.77 times Full PopEvo, while removing mastered
raises it on Spa to 3.44 times. Removing regression also raises Spa to 2.97
times despite its small aggregate change. Some individual cells remain below
1.00, so the evidence supports complementary effects across tasks rather
than a uniform benefit on every case.

An ablation can improve an isolated case, but each removal causes larger
degradation elsewhere. The complete PopEvo has the lowest aggregate MAE and
more balanced task-wise behavior, motivating retention of all four signals.

\subsubsection{Downstream Adversarial-Example Detection}
\label{sec:downstream-detection}

In visual recognition, local intrinsic dimension can summarize how a
classifier's hidden feature space expands around an image, providing a local
geometric description of its representation. Prior work found different LID
characteristics for clean and adversarial images in hidden layers and used
them for detection~\citep{ma2018characterizing}; related detectors also
exploit neighbor ranks and distances in classifier
activations~\citep{cohen2020detecting}. This motivates a direct application
test of estimator design: we ask whether estimators evolved for synthetic LID
accuracy improve clean--adversarial separation on
MNIST~\citep{lecun1998gradient}, SVHN~\citep{netzer2011reading}, and
CIFAR-10~\citep{krizhevsky2009learning}. For each image, the estimator
converts a local neighborhood of the fixed classifier's hidden features into
a detector input.
We compare Original ESS with estimators evolved using Simple Average and
PopEvo, measuring ROC-AUC for five attacks: FGSM~\citep{goodfellow2015explaining},
BIM-A and \mbox{BIM-B}~\citep{kurakin2017adversarial},
JSMA~\citep{papernot2016limitations}, and CW-$L_2$~\citep{carlini2017towards}.
These span a single-step gradient perturbation (FGSM), iterative gradient
variants with different stopping rules (BIM-A/B), saliency-guided pixel
changes (JSMA), and $L_2$-optimized perturbations (CW-$L_2$). The
representation layer, classifier, and data split are fixed across estimator
sources, so ROC-AUC measures the downstream effect of changing the LID
estimator under a common detector. We report each attack separately and
average the five AUCs within each dataset, retaining the distinction between
perturbation mechanisms.

\begin{table}[!t]
  \centering
  \caption{Downstream adversarial-example detection ROC-AUC (\%) using Original ESS,
    Simple Average, and PopEvo. Mean averages five attacks; gains use unrounded values.}
  \label{tab:downstream-rocauc}
  \scriptsize
  \setlength{\tabcolsep}{4pt}
  \begin{tabular*}{\columnwidth}{@{\extracolsep{\fill}}llrrr@{}}
    \toprule
    Dataset & Attack & Original ESS & Simple Avg. & PopEvo \\
    \midrule
    MNIST & FGSM & 92.41 & 90.40 & 91.43 \\
      & BIM-A & 69.41 & 72.18 & 73.84 \\
      & BIM-B & 87.46 & 86.61 & 87.95 \\
      & JSMA & 63.11 & 63.37 & 68.56 \\
      & CW-$L_2$ & 67.66 & 70.02 & 69.14 \\
      & \textbf{Mean} & \textbf{76.01} & \textbf{76.52} & \textbf{78.18} \\
    \midrule
    SVHN & FGSM & 85.66 & 82.32 & 82.57 \\
      & BIM-A & 79.15 & 78.98 & 78.41 \\
      & BIM-B & 88.14 & 87.39 & 88.18 \\
      & JSMA & 58.02 & 59.48 & 65.29 \\
      & CW-$L_2$ & 79.02 & 79.37 & 77.36 \\
      & \textbf{Mean} & \textbf{78.00} & \textbf{77.51} & \textbf{78.36} \\
    \midrule
    CIFAR-10 & FGSM & 80.18 & 76.78 & 80.18 \\
      & BIM-A & 73.80 & 73.80 & 75.25 \\
      & BIM-B & 87.90 & 83.00 & 88.83 \\
      & JSMA & 61.56 & 60.59 & 62.07 \\
      & CW-$L_2$ & 85.84 & 88.00 & 87.53 \\
      & \textbf{Mean} & \textbf{77.86} & \textbf{76.43} & \textbf{78.77} \\
    \bottomrule
  \end{tabular*}
\end{table}

\begin{figure}[!t]
  \centering
  \includegraphics[width=\columnwidth]{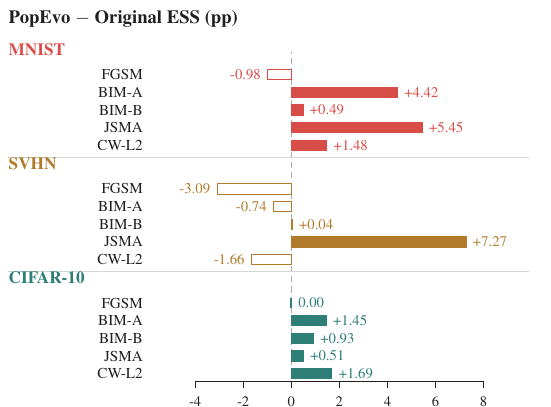}
  \caption{\textbf{Downstream adversarial-example detection.}
    PopEvo's attack-wise ROC-AUC change from Original ESS in percentage points.}
  \label{fig:downstream-results}
\end{figure}

Table~\ref{tab:downstream-rocauc} shows that PopEvo achieves the highest
mean ROC-AUC on all three datasets: 78.18\% on MNIST, 78.36\% on SVHN, and
78.77\% on CIFAR-10. These exceed Original ESS by 2.17, 0.36, and 0.92
percentage points, respectively, and Simple Average by 1.66, 0.85, and
2.34 points. The consistent lead over both baselines indicates that the
evaluator used during evolution matters for downstream detection, even
though detection performance is absent from the search objective.

Figure~\ref{fig:downstream-results} shows where the largest gains arise.
On MNIST and SVHN, JSMA has the lowest Original ESS ROC-AUC (63.11\% and
58.02\%); PopEvo raises it by 5.45
and 7.27 points, respectively. MNIST also gains 4.42 points on BIM-A. With
the detector held fixed, these changes suggest that the evolved LID estimates
provide more useful rankings where the original neighborhood signal is weak.
On CIFAR-10, PopEvo improves BIM-A by 1.45 points, BIM-B by 0.93, JSMA by
0.51, and CW-$L_2$ by 1.69, while FGSM stays at 80.18\%. The mean rises from
77.86\% to 78.77\%. This differs from SVHN, where JSMA contributes most of
the average gain: on CIFAR-10, improvements span iterative gradient,
saliency-guided, and optimization-based attacks. Together, the per-attack
results show that feedback-guided estimator search can improve LID-based
detection beyond the synthetic benchmark on which it was selected.

\subsubsection{Coding-Agent Harnesses}
\label{sec:coding-agent-harnesses}
General-purpose coding agents such as Codex~\citep{openai2026codex} and
Claude Code~\citep{anthropic2026claudecode} can inspect repositories, revise
programs, and run development tools within one workflow. These capabilities
make them practical controllers for iterative program search. We test whether
PopEvo's population feedback adds useful guidance when such agents drive LID
estimator search. For each agent, we compare its native workflow with a
PopEvo-augmented harness. Each pair uses the same agent, benchmark, and native
coding workflow; the added feedback guides candidate selection and revision.

\begin{figure}[t]
  \centering
  \begingroup
  \captionsetup{justification=raggedright,singlelinecheck=false}
  \begin{minipage}[t]{\linewidth}
    \vspace{0pt}\centering
    \begin{minipage}[t]{0.485\linewidth}
      \vspace{0pt}\centering
      {\footnotesize\bfseries\strut Harness performance\par}
      \smallskip
      \includegraphics[width=\linewidth]{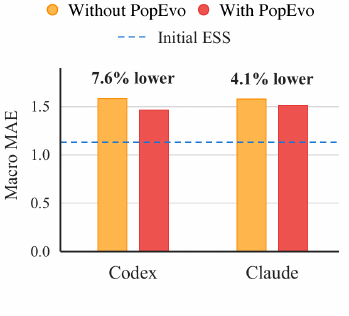}
      \par\smallskip{\scriptsize\strut (a) Harness Macro MAE}
    \end{minipage}\hfill%
    \begin{minipage}[t]{0.485\linewidth}
      \vspace{0pt}\centering
      {\footnotesize\bfseries\strut Task-level trade-offs\par}
      \smallskip
      \includegraphics[width=\linewidth]{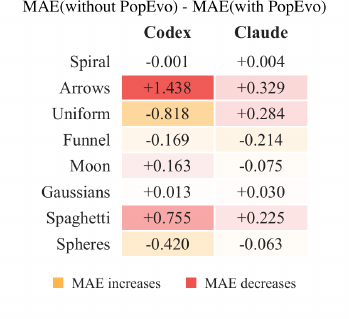}
      \par\smallskip{\scriptsize\strut (b) Task-level MAE change}
    \end{minipage}
    \captionof{figure}{\textbf{Coding-agent harness comparisons.}
    Macro MAE with the initial ESS reference (left) and task-level MAE
    reductions from PopEvo (right); positive values indicate improvement.}
    \label{fig:harness-comparisons}
  \end{minipage}
  \endgroup
\end{figure}

Figure~\ref{fig:harness-comparisons} shows that PopEvo reduces Macro MAE from 1.585 to
1.465 for Codex (7.6\%) and from 1.577 to 1.512 for Claude Code (4.1\%).
Both remain above the initial ESS reference of 1.133.

The task-level panel explains the aggregate changes. Both agents improve
on Arrows (by 1.438 for Codex and 0.329 for Claude Code) and Spaghetti
(by 0.755 and 0.225), but both worsen on Funnel and Spheres. Uniform
reverses direction across agents: Codex loses 0.818 MAE with feedback,
whereas Claude Code gains 0.284. The Arrows gain alone exceeds Codex's net
eight-task improvement. Feedback improves four of eight tasks for Codex and
five for Claude Code; the shared gains on Arrows and Spaghetti show that the
same population feedback can guide both coding agents.

\section{Conclusion}

We introduced PopEvo, a population-feedback-driven evaluator for LLM-guided
LID estimator optimization. It audits archived programs on shared instances
and turns population dispersion, condition-dependent rankings, and historical
regression into task priorities and fitness weights for subsequent search.

PopEvo improves the starting ESS and FLIPD estimators in all six backbone
settings and leads the compared evaluators in five. For LIDL, it improves all
six backbone--$\delta$ settings and leads in five. Ablations show complementary
benefits from frontier, blind-spot, mastered, and regression feedback. With the
classifier fixed, a PopEvo-evolved estimator improves mean adversarial-example
detection ROC-AUC on MNIST, SVHN, and CIFAR-10. Coding-agent tests also reduce
error for both agents, although their results remain above initial ESS. Future
work could optimize downstream utility while preserving task coverage and
regression checks.

\FloatBarrier
\section*{\pdfbookmark[0]{LLM Usage Statement}{llm-usage}LLM Usage Statement}
DeepSeek V4 Pro, Claude Sonnet 5, and GPT-5.6 Terra served as program-generation
backbones in the reported estimator-evolution experiments. OpenAI Codex
assisted with manuscript wording, figure and table layout, numerical
consistency checks, and LaTeX formatting.
The authors remain responsible for all scientific claims, reported results,
citations, figures, and final wording.

{\small
\pdfbookmark[0]{References}{references}
\bibliographystyle{ieeenat_fullname}
\bibliography{main}
}

\twocolumn[{%
  \pdfbookmark[0]{Appendices}{appendices}%
  \begin{center}
    \Large\bfseries Appendices
  \end{center}
  \vspace{0.5em}
}]
\appendix
\counterwithin{equation}{section}
\section{PopEvo Algorithm}
\label{app:popevo}

\subsection{Complete Evolution Procedure}

Each evaluator uses its own fixed text template for the instructions required
by that evaluator. We denote the template used at reflection state \(r\) by
\(b_r\); its prewritten content is neither manually invoked nor rewritten
during evolution. The complete PopEvo procedure is given below.

\newcounter{popevoalgorithm}
\renewcommand{\thepopevoalgorithm}{\thesection.\arabic{popevoalgorithm}}
\par\medskip
\noindent
\refstepcounter{popevoalgorithm}\label{alg:popevo}
\begingroup
\setlength{\fboxsep}{5pt}
\fbox{%
\begin{minipage}{0.955\linewidth}
\small
\textbf{Algorithm \thepopevoalgorithm: PopEvo-guided program evolution}
\vspace{2pt}\hrule\vspace{4pt}
\providecommand{\algline}[2]{\noindent\makebox[1.8em][r]{\textbf{#1:}}\hspace{0.35em}\parbox[t]{\dimexpr\linewidth-2.3em\relax}{#2}\par}
\algline{1}{\textbf{Input:} initial estimator \(f_0\), task groups \(\{\mathcal T_g\}_{g=1}^{G}\), conditions \(\mathcal C=\{c_j\}_{j=1}^{J}\), evaluator-specific fixed text template \(b_r\), reflection schedule \(\mathcal T_{\mathrm{ref}}\), and evolution budget \(T\).}
\algline{2}{Initialize archive \(\mathcal A_0\) with \(f_0\), uniform priorities \(P_0(g)=1/G\), historical references \(L_{0,g}^{\star}=+\infty\), and reflection index \(r=0\).}
\algline{3}{\textbf{for} \(t=1,\ldots,T\) \textbf{do}}
\algline{4}{\quad Generate \(f_t\) with the LLM from archived programs using the evaluator-specific fixed text template \(b_r\).}
\algline{5}{\quad Sample \(K\) task groups without replacement according to \(\mathbf P_r\).}
\algline{6}{\quad Evaluate \(f_t\), aggregate the selected group losses using \(\mathbf P_r\), and obtain \(q_t\).}
\algline{7}{\quad Update the evolutionary archive with \((f_t,q_t)\).}
\algline{8}{\quad \textbf{if} \(t\in\mathcal T_{\mathrm{ref}}\) \textbf{then}}
\algline{9}{\qquad Select \(N\) distinct valid archived programs and construct the shared audit tensor \(\mathbf L_r\).}
\algline{10}{\qquad Compute \(H_{r,g},D_{r,g},C_{r,g},R_{r,g}\), construct \(\boldsymbol\phi_{r,g}\), and update \(L_{r+1,g}^{\star}\).}
\algline{11}{\qquad Derive \(\mathbf P_{r+1}\); set \(r\leftarrow r+1\).}
\algline{12}{\quad \textbf{end if}}
\algline{13}{\textbf{end for}}
\algline{14}{\textbf{Output:} the final archive for the prescribed program-selection procedure.}
\end{minipage}}
\endgroup
\par\medskip

\subsection{Two-Condition Specialization}
\label{app:two-condition}

The formulation in Section~\ref{sec:population-reflection} supports an
arbitrary predefined condition set \(\mathcal C\). The experiments instantiate
it with \(J=2\), corresponding to clean and noisy evaluations. In this case,
Equation~\ref{eq:condition-discordance} reduces to
\begin{equation}
C_{r,g}
=
\frac{1}{|\mathcal E_{r,g}^{1,2}|}
\sum_{(p,q)\in\mathcal E_{r,g}^{1,2}}
\mathbb I\!\left[
\Delta_{r,p,q,g}^{(c_1)}
\Delta_{r,p,q,g}^{(c_2)}<0
\right].
\label{eq:two-condition-discordance}
\end{equation}
We set \(C_{r,g}=0\) when \(\mathcal E_{r,g}^{1,2}\) is empty. This is the
two-condition instance used in the reported experiments; the general
formulation describes how the same diagnostic extends to larger predefined
condition sets.

\section{Proof of the Calibrated Feedback Gain Bound}
\label{app:feedback-calibration-proof}

Fix a reflection state $s$ and abbreviate
$J_s$, $\mathbf u_s$, $\bar u_s$, $a_s$, $b_s$,
$\varepsilon_s$, and $M_s$ by
$J$, $\mathbf u$, $\bar u$, $a$, $b$, $\varepsilon$, and $M$.
All statements below are conditional on the alignment and smoothness
assumptions in Theorem~\ref{thm:feedback-gain}. Let $\mathbf P_0=\mathbf 1/G$ and
$\boldsymbol\Delta=\mathbf P^{\mathrm{PopEvo}}-\mathbf P_0$.

\paragraph{Direction of the priority update.}
From Equation~\ref{eq:feedback-calibration-priority},
\begin{equation}
\Delta_g
=\frac{1-\rho}{G\bar u}\bigl(u(g)-\bar u\bigr).
\label{eq:feedback-calibration-delta}
\end{equation}
Thus $\mathbf 1^\top\boldsymbol\Delta=0$: the update redistributes
probability mass among task groups. Define
\begin{align*}
\operatorname{Var}_G(\mathbf u)
&=\frac{1}{G}\sum_g\bigl(u(g)-\bar u\bigr)^2,\\
\operatorname{Dev}_G(\mathbf u)
&=\frac{1}{G}\sum_g|u(g)-\bar u|.
\end{align*}
Because $\sum_g(u(g)-\bar u)=0$,
Equation~\ref{eq:feedback-calibration-delta} gives
\begin{equation}
\mathbf u^\top\boldsymbol\Delta
=\frac{1-\rho}{\bar u}
\operatorname{Var}_G(\mathbf u)\geq 0.
\label{eq:feedback-calibration-signal}
\end{equation}
The corresponding norm identities are
\begin{equation}
\begin{aligned}
\|\boldsymbol\Delta\|_1
&=\frac{1-\rho}{\bar u}\operatorname{Dev}_G(\mathbf u), \\
\|\boldsymbol\Delta\|_2^2
&=\frac{(1-\rho)^2}{G\bar u^2}\operatorname{Var}_G(\mathbf u).
\end{aligned}
\label{eq:feedback-calibration-norms}
\end{equation}

\paragraph{Lower bound on continuation gain.}
The $M$-Lipschitz gradient assumption along
$\mathbf P_0+t\boldsymbol\Delta$, $0\leq t\leq1$, implies
\begin{equation}
J(\mathbf P_0+\boldsymbol\Delta)-J(\mathbf P_0)
\geq
\nabla J(\mathbf P_0)^\top\boldsymbol\Delta
-\frac{M}{2}\|\boldsymbol\Delta\|_2^2.
\label{eq:feedback-calibration-taylor}
\end{equation}
To see this, integrate the gradient along the segment. At position $t$,
the difference from $\nabla J(\mathbf P_0)$ has norm at most
$Mt\|\boldsymbol\Delta\|_2$; its contribution to the integral is therefore
bounded below by $-Mt\|\boldsymbol\Delta\|_2^2$. Integrating from $0$ to
$1$ yields the last term in Equation~\ref{eq:feedback-calibration-taylor}.

By Equation~\ref{eq:feedback-calibration-assumption},
\[
\nabla J(\mathbf P_0)
=b\mathbf 1+a\mathbf u+\mathbf e,
\qquad
\|\mathbf e\|_\infty\leq\varepsilon.
\]
The common offset contributes nothing because
$\mathbf 1^\top\boldsymbol\Delta=0$. Also,
$\mathbf e^\top\boldsymbol\Delta
\geq-\varepsilon\|\boldsymbol\Delta\|_1$.
Consequently,
\begin{equation}
\nabla J(\mathbf P_0)^\top\boldsymbol\Delta
\geq
a\mathbf u^\top\boldsymbol\Delta
-\varepsilon\|\boldsymbol\Delta\|_1.
\label{eq:feedback-calibration-first-order}
\end{equation}

Substituting Equation~\ref{eq:feedback-calibration-first-order} into
Equation~\ref{eq:feedback-calibration-taylor}
proves Equation~\ref{eq:feedback-calibration-gain} in the main text.
Using Equations~\ref{eq:feedback-calibration-signal} and
\ref{eq:feedback-calibration-norms} also gives
\begin{equation}
\begin{aligned}
&J(\mathbf P^{\mathrm{PopEvo}})-J(\mathbf P_0) \\
&\quad\geq
\frac{1-\rho}{\bar u}
\left[
a\operatorname{Var}_G(\mathbf u)
-\varepsilon\operatorname{Dev}_G(\mathbf u)
\right] \\
&\qquad-\frac{M(1-\rho)^2}{2G\bar u^2}
\operatorname{Var}_G(\mathbf u).
\end{aligned}
\label{eq:feedback-calibration-expanded-gain}
\end{equation}
The bound is positive when the score-alignment term exceeds the
calibration-error and curvature terms.

\section{Benchmark Rationale and Experimental Protocol}
\label{app:protocol}

\subsection{Why a Diverse LID Benchmark Is Needed}
\label{app:benchmark-rationale}

Our evaluation follows the concerns raised by \citet{lidbenchmarks}:
simple synthetic data have known dimension but limited geometry, whereas
realistic data have relevant complexity but usually unknown LID. Success
on the former does not establish accuracy on the latter. In program
evolution, a narrow evaluator can therefore reward specialization without
exposing failures.

\noindent\textbf{Geometry and representation both matter.}
Representing the same manifold in another domain can change estimation
accuracy despite preserving intrinsic dimension. Curvature, boundaries,
changing thickness, and nearby manifold regions are further
stressors~\citep{lidbenchmarks}. These findings motivate diverse task groups
and task-wise errors: success on one simple distribution need not
generalize, and a favorable average can hide severe failures.

\noindent\textbf{Controlled conditions expose different failure modes.}
The study probes estimators using transformations with known dimensional
effects and reports sample-size sensitivity~\citep{lidbenchmarks}. This
motivates controlled comparisons beyond aggregate error. Our paired clean
and noisy evaluations test whether candidate rankings remain stable under
perturbation.

\noindent\textbf{Implications for PopEvo.}
These findings motivate, rather than validate, PopEvo. Shared failures
motivate blind-spot feedback; program differences and ranking changes
across conditions motivate frontier feedback. Historical regression
checks for lost capabilities, while mastered-state feedback retains
easier-group coverage.

\subsection{Dataset Construction and Reporting}
\label{app:dataset-details}
The evolution dataset combines 24 synthetic manifolds generated with
scikit-dimension v0.3.4~\citep{bac2021scikitdimension} and heterogeneous-LID
mixtures. Tasks form eight equally weighted groups by geometry and LID.
Each synthetic manifold has a clean version and a Gaussian-noise version
with $\sigma=0.01$.

Final accuracy is evaluated on the external LID-Benchmarks
datasets~\citep{lidbenchmarks}, not the evolution suite. ESS and FLIPD
results aggregate eight groups; LIDL uses the seven tasks available in
the source results (Table~\ref{tab:main-results-rewrite}), not eight groups.
Within each estimator family, all evaluators use the same reported test set.

The search loss and the reported accuracy have different roles.
Equation~\ref{eq:query-error} defines the clipped relative error used to
guide evolution, whereas the main table reports Macro MAE and task-group
wins. Macro MAE gives equal weight to the reported groups or tasks.
Wins count those on which the evolved estimator improves over its
corresponding initialization. A lower Macro MAE need not imply more wins:
large gains on a few tasks can coexist with smaller losses elsewhere.
Neither metric should be substituted for the other, and internal
evaluator scores are not common accuracy measurements across methods.

\subsection{Estimator Initialization and Parameter Selection}
\label{app:estimator-initialization}

\noindent\textbf{ESS.}
ESS~\citep{johnsson2014lowbias} is the primary initialization.
Comparisons use the same estimator program and generation prompt within
each backbone and setting, isolating evaluation feedback from
initialization differences.

\noindent\textbf{FLIPD without manual or oracle time selection.}
FLIPD~\citep{kamkari2024geometric} estimates depend on diffusion time \(t\).
The benchmark study reports that
the expected knee in the estimate-versus-time curve can be difficult
to identify reliably. For datasets with known LID, that study chooses
the time yielding the lowest test-set MAE; for unknown-LID datasets,
it uses a modified knee-based heuristic~\citep{lidbenchmarks}.
These are distinct selection procedures, and the former benefits
from access to the target dimension.

Our aim is to test whether LLM-guided program search can improve estimator
design without manual, dataset-specific intervention. Accordingly, in our
FLIPD experiments, we do not manually select a favorable
diffusion time for each dataset, visually choose a knee, or replace
the reported output with the time giving the smallest ground-truth
MAE. In particular, we omit the test-label-guided time sweep used for
the known-LID comparison in the benchmark study. All evaluators begin
with the same FLIPD implementation within a comparison; any improvement
must come from the automated program-search procedure, without a
separate human-selected time correction.

Our FLIPD results therefore measure the ability
to improve the supplied initialization under this restriction, not
the performance of an optimally tuned FLIPD implementation. Their
absolute MAE should not be compared as a like-for-like reproduction
of an oracle-tuned result from the benchmark paper.

\noindent\textbf{LIDL sensitivity settings.}
The benchmark analysis by \citet{lidbenchmarks} reports that
LIDL~\citep{tempczyk2022lidl} is sensitive to its scale parameter
\(\delta\). We therefore
report \(\delta=9\) and \(\delta=8\) separately, retaining all evaluator
results at both settings rather than collapsing them into a
best-setting score. The relevant comparison is improvement over
the corresponding initialization within each setting.

\subsection{ESS Search Budget}
\label{app:protocol-details}

OpenEvolve provides the common program-evolution framework. For the ESS
searches, Simple Average, GroupDRO, CVaR, and PopEvo each record 100
candidate evaluations under the same search budget.

Population reflections reevaluate existing archived programs locally;
they are not additional program-generation rounds.

\subsection{PopEvo-Specific Evaluation Settings}
\label{app:popevo-settings}

For the eight-group setting, PopEvo reevaluates eight distinct valid
archived programs on shared instances under the two prescribed
conditions. It begins with uniform task priorities and samples four
groups per candidate evaluation. At scheduled reflections, the
shared audit updates the task priorities and historical references;
between reflections these quantities remain fixed.
The evaluator configuration is $L_{\max}=4$, $\epsilon=10^{-6}$, $\alpha=0.5$,
$(w_F,w_B,w_R,w_M)=(0.50,0.25,0.15,0.10)$, and $\rho=0.1$.
The clean/noisy specialization is given in
Appendix~\ref{app:two-condition}.

\subsection{Baseline Implementations}
\label{app:baseline-details}

Simple Average uniformly samples four of eight groups without replacement
and averages their losses. GroupDRO~\citep{sagawa2020groupdro} emphasizes
poorly performing groups; CVaR~\citep{rockafellar2000optimization} emphasizes
the high-loss tail on the same groups.
All evaluators share benchmark instances and the same search budget.

The comparison concerns the evaluator guiding search, not equality
of the numerical fitness values it assigns. Final results are
therefore assessed by the common accuracy measures in
Appendix~\ref{app:dataset-details}. Component ablations remove one
PopEvo feedback signal while keeping the remaining search procedure
unchanged. Aggregate MAE and task-wise errors are both retained,
since eliminating a signal can help an isolated task while worsening
performance elsewhere.

\subsection{Downstream Evaluation and Coding-Agent Comparisons}
\label{app:downstream-details}

For adversarial-example detection, we evaluate on MNIST, SVHN, and CIFAR-10
against FGSM, BIM-A, BIM-B, JSMA, and CW-$L_2$. LID-based
detection~\citep{ma2018characterizing} uses the same representation layer,
classifier, and data split for every estimator source.

ROC-AUC is an application-level outcome, not a direct measure of
ground-truth LID accuracy. This experiment asks whether changes
selected on the synthetic estimation suite remain useful for detection.
The main paper reports attack-wise changes and dataset means, so an aggregate
benefit is not interpreted as improvement against every attack.

The coding-agent comparisons pair each agent's native workflow with
a PopEvo-augmented version. PopEvo lowers Macro MAE for both agents,
but neither augmented workflow surpasses the initial ESS reference.
Task-level gains and losses are reported together.

\section{Design Ideas from PopEvo-Evolved Estimators}
\label{app:search-generated-ideas}

We present six high-performing executable estimators retained from
PopEvo-guided evolution: two ESS, one FLIPD, and three LIDL programs. We
distill the central decision rules behind these programs to show how the
search results can inform future LID estimator design. The pseudocode omits
implementation details such as array validation, cached indices, and tuned
thresholds while retaining the choices that change how each estimator uses
its geometric evidence.

\subsection{ESS: Angular Evidence, Neighborhood Scale, and Fallback}

ESS~\citep{johnsson2014lowbias} infers dimension from the angular geometry of
neighbor pairs. The selected ESS programs address two different weaknesses:
the first makes a fixed-scale angular estimate more dependable under
numerical degeneracy, while the second brings in query-dependent scale and
distance evidence when angular estimates vary across neighborhoods.

\paragraph{Fixed-scale ESS with graded fallback (ESS-A).}
The first program retains a bounded, fixed prefix of neighbors. It computes
the ESS statistic through a Gram matrix of centered vectors and uses two
successive distance-based alternatives only if the angular calculation
cannot yield a usable statistic.

\begin{center}
\begin{minipage}{0.96\linewidth}
\hrule\vspace{3pt}
\footnotesize\ttfamily
k <- bounded fixed neighbor prefix\par
X <- center(V[:k]); G <- X * transpose(X)\par
s <- sum(sine vols from G) / sum(weights)\par
if valid(s): return ESS interpolation(s)\par
b <- distance MLE(R[:k])\par
if invalid(b): b <- TWO-NN(R[:2])\par
return b\par
\vspace{3pt}\hrule
\end{minipage}
\end{center}

The Gram matrix supplies squared norms and cross-products for every neighbor
pair; their determinant gives a nonnegative sine volume. The ESS reference
sequence then maps the normalized angular statistic to a dimension. If the
pair weights have no finite, positive total, the program estimates dimension
from neighbor-distance ratios using maximum likelihood. If that too fails,
it uses the first two distances. Thus, this design keeps the original angular
signal whenever it is available, while defining a clear path through two
forms of geometric degeneracy. Its neighborhood size remains shared across
queries, so its main contribution is reliable evidence use rather than
adaptive scale selection.

Before ESS interpolation, the program constrains the angular statistic to
the supported reference range. This prevents a numerical value at the edge
of the sequence from indexing beyond its calibrated dimensions. The
fallback chain also preserves the distinction between a geometric estimate
and an emergency output: the distance estimator is not blended into every
query, and the two-neighbor rule is reached only after the broader
distance-ratio estimate is unusable. These details make the path from
angular evidence to the returned dimension explicit.

\paragraph{Multi-scale ESS and MLE fusion (ESS-B).}
The second program evaluates several neighborhood sizes. Variation in
consecutive distance ratios adds one query-specific size to a small set of
preset scales; it does not replace those scales. At each size, the program
computes both the ESS angular estimate and a distance-based MLE estimate.

\begin{center}
\begin{minipage}{0.96\linewidth}
\hrule\vspace{3pt}
\footnotesize\ttfamily
kq <- scale from neighbor-distance ratios\par
K <- preset scales plus kq\par
for k in K:\par
\hspace*{1em}(a[k], c[k]) <- ESS and angular conf.\par
\hspace*{1em}r[k] <- distance MLE\par
A <- median(valid a[k]); R <- median(r[k])\par
w <- f(mean confidence, agreement(A, R))\par
return w*A + (1-w)*R\par
\vspace{3pt}\hrule
\end{minipage}
\end{center}

The angular confidence summarizes dispersion among normalized pairwise sine
volumes. The program uses the median across valid scales for each evidence
source, then increases or decreases the ESS weight according to confidence
and the relative ESS--MLE discrepancy. If one source is unavailable, it uses
the other. It also subsamples vector pairs in larger neighborhoods to bound
the angular computation. This structure treats variation in neighborhood
scale as useful information: stable angular estimates receive more weight,
while disagreement makes the radial estimate more influential.

The query-specific candidate size is derived from variation in consecutive
log distance ratios, so it reacts to the observed spacing of neighbors
without searching against a test label. At each scale, the angular
confidence combines robust and conventional dispersion summaries of the
normalized pairwise sine volumes. A concentrated collection of pairwise
angles supports the ESS estimate; a broad collection weakens that support.
The final weight also depends on whether the median ESS and MLE estimates
agree. The rule therefore distinguishes uncertainty within the angular
calculation from disagreement between two kinds of geometric evidence.

\subsection{FLIPD: Interpreting the Diffusion-Time Curve}

FLIPD~\citep{kamkari2024geometric} provides an estimated dimension at each
diffusion time. A single time or a single curve knee can be unreliable across
queries. The selected program therefore constructs several candidate
summaries of the same trajectory and combines the valid ones, rather than
selecting a time from test-set error.

\paragraph{Consensus among curve features.}
The program first orders the diffusion times and smooths the dimension curve.
It then examines knees on several overlapping time ranges with multiple
sensitivity settings, an exponential asymptote, a plateau after a sharp
drop, and summaries of the middle time range.

\begin{center}
\begin{minipage}{0.94\linewidth}
\hrule\vspace{4pt}
\footnotesize\ttfamily
(t, y) <- sorted times and smoothed curve\par
C <- empty candidate set\par
for window in early, middle, full:\par
\hspace*{1em}C <- C + valid knees(y[window])\par
C <- C + valid exponential asymptote(y)\par
C <- C + valid post-drop plateau(y)\par
C <- C + middle-range summaries(y)\par
return clip(weighted median(C), 0, D)\par
\vspace{4pt}\hrule
\end{minipage}
\end{center}

The windows let the program compare transitions visible at different parts
of the trajectory; varying knee sensitivity reduces dependence on one
threshold. The asymptote represents the late-time trend, whereas the
post-drop plateau captures a locally stable region after a rapid change.
Middle-range quantiles provide candidates when a distinct knee or plateau
is absent. A weighted median limits the influence of a single discrepant
candidate, and the output is restricted to the ambient-dimension interval.
The entire inference rule uses the estimated curve and its diffusion times,
with no ground-truth-guided time choice.

The candidate generators have different failure behavior. A knee may be
ambiguous in one time window but visible in another; a weak knee can receive
less weight than a clear one. The asymptote is accepted only when its fitted
value is finite, within the admissible range, and compatible with the curve.
The plateau rule looks after the steepest drop for a run of small local
changes. Middle-range summaries remain available when neither a knee nor a
plateau is convincing. This division of labor is the main advantage of a
curve-level rule: no single diagnostic must succeed on every query, yet the
program still produces one bounded estimate.

\subsection{LIDL: Aggregating Likelihood Slopes Across Scales}

LIDL~\citep{tempczyk2022lidl} converts the slope of negative log likelihood
against log perturbation scale into a dimension estimate. The three selected
programs keep this relation but use different summaries of slope evidence.
They respectively emphasize pairwise comparisons over the scale range,
residual-aware adjustment of a global fit, and adjacent-scale changes.

\paragraph{Pairwise slopes with a local correction (LIDL-A).}
The first LIDL program sorts positive perturbation scales and replaces
non-finite likelihood values with per-scale medians. It forms slopes between
all pairs of log scales, so each estimate is supported by many comparisons
rather than one fitted line.

\begin{center}
\begin{minipage}{0.96\linewidth}
\hrule\vspace{3pt}
\footnotesize\ttfamily
x <- log(sorted positive scales)\par
y <- finite NLL, with per-scale imputation\par
S[i,j] <- (y[j] - y[i]) / (x[j] - x[i])\par
g <- weighted median(S, log-scale gap)\par
l <- weighted median(S, small-scale wt.)\par
b <- g + one-sided correction toward l\par
return clip(D - b, 0, D)\par
\vspace{3pt}\hrule
\end{minipage}
\end{center}

Pairs spanning a wider range receive more weight in the global median. A
second median emphasizes pairs involving smaller scales, and contributes
only when its slope exceeds the global estimate. This one-sided correction
preserves the global estimate when the local evidence points in the other
direction. The design combines broad scale coverage with a controlled
response to the small-scale region.

Weighting a pair by its separation in log scale prevents very close scales
from dominating the global summary merely because they generate many local
comparisons. The smaller-scale version changes the pair weights rather than
discarding the remaining scales. Moreover, the correction is one-sided: a
smaller local slope does not lower the global slope. If pairwise summaries
are unusable, the implementation falls back to a global linear fit. These
choices make the estimator sensitive to local asymptotic behavior while
retaining a full-range reference.

\paragraph{Global fit with residual-aware adjustment (LIDL-B).}
The second LIDL program begins with an ordinary least-squares slope over the
supplied log scales. It then evaluates each scale's residual against that
fit and gives smaller weights to observations with larger residuals when
forming an additional slope contribution.

\begin{center}
\begin{minipage}{0.94\linewidth}
\hrule\vspace{4pt}
\footnotesize\ttfamily
b0 <- least-squares slope(NLL, log scales)\par
e <- residuals from the global fit\par
w <- inverse clipped residual magnitude\par
b1 <- residual-weighted slope contribution\par
b <- blend(b0, b1)\par
return clip(D - b, 0, D)\par
\vspace{4pt}\hrule
\end{minipage}
\end{center}

The global fit retains evidence from the full perturbation range. The
residual-weighted term changes how individual scale observations influence
the final slope when the likelihood curve departs from a straight line.
Unlike the first program, this design does not enumerate all scale pairs;
it modifies a single global slope using the fit's own residuals.

The residual weights are inverse to residual magnitude with a lower bound
that prevents extreme weights near zero residual. The weighted contribution
is blended with the original slope, so an isolated deviation changes the
estimate without wholly replacing the global trend. This is a heuristic
residual-aware correction in the selected program, not a separate standard
weighted least-squares fit. It illustrates a shorter route to slope
adaptation than enumerating every pair of perturbation scales.

\paragraph{Adjacent-scale upper-quantile slope (LIDL-C).}
The third LIDL program keeps only finite scale columns and sorts them by
perturbation size. It computes slopes between consecutive log scales and
uses an upper quantile rather than a global regression or a median over all
pairs.

\begin{center}
\begin{minipage}{0.94\linewidth}
\hrule\vspace{4pt}
\footnotesize\ttfamily
keep finite positive scales; sort by scale\par
s[j] <- diff(NLL)[j] / diff(log scale)[j]\par
b <- upper quantile of valid s[j]\par
return clip(D - b, 0, D)\par
\vspace{4pt}\hrule
\end{minipage}
\end{center}

This deliberately local rule depends on changes between neighboring scales.
Selecting an upper slope quantile makes it respond to the stronger local
likelihood changes while remaining simpler than the pairwise or
residual-adjusted alternatives. Across the three LIDL programs, the search
varies how global and local evidence enters the slope estimate.

In the implementation, the upper quantile is the 70th percentile of valid
adjacent slopes. This choice favors a stronger local likelihood response
when the slope changes along the scale axis. It is distinct from taking the
steepest individual step, which could be dominated by one unstable interval.
If too few valid scales remain to form an adjacent slope, the program returns
the ambient dimension as a defined fallback. The result is a compact
alternative to fitting one line over the full perturbation range.

\subsection{Design Lessons Across Estimator Families}

\paragraph{Reliability can be estimated from the available signal.}
The programs use different internal indications of when their preferred
evidence is trustworthy. ESS-A checks whether angular pair weights support
a finite statistic. ESS-B measures angular dispersion and compares its
angular and radial summaries. FLIPD retains several valid curve
interpretations and uses a weighted median to limit the effect of a
discrepant candidate. The LIDL variants use medians over pairwise slopes,
residual-based weights, or a quantile of adjacent slopes. These mechanisms
do not require a separate predictor of estimator error at inference time;
they derive the relevant diagnostics from the same neighborhood or curve
used to estimate dimension.

\paragraph{Scale need not be a single global choice.}
Neighborhood size, diffusion time, and perturbation scale play analogous
roles in the three families: each determines which part of the geometric
signal influences the estimate. ESS-B supplements fixed neighborhoods with
a distance-ratio-derived scale and aggregates across valid sizes. FLIPD
looks for knees and other features on multiple time windows. LIDL-A uses
both global and smaller-scale-weighted slopes, whereas LIDL-C uses only
adjacent-scale changes. The examples therefore suggest treating scale
selection and scale aggregation as part of an estimator's executable
decision rule, rather than assuming one setting behaves equally well for
all queries.

\paragraph{Fallback and fusion solve different problems.}
ESS-A invokes a radial estimator when the angular statistic cannot be
formed; its fallback addresses invalid computation. ESS-B combines angular
and radial estimates even when both are valid, because their relative
confidence and agreement contain information. FLIPD similarly combines
several valid curve summaries, while its ambient-dimension return handles
cases with no usable candidate. Distinguishing these two roles helps make
the search-generated programs interpretable: a fallback preserves a valid
output, whereas fusion changes how competing evidence contributes to that
output. Across the six examples, PopEvo-guided evolution alters estimator
structure, not only numerical parameter values.

\end{document}